\documentclass[9pt,conference]{IEEEtran}
\IEEEoverridecommandlockouts

\usepackage{cite}
\usepackage{amsmath,amssymb,amsfonts}
\usepackage{algorithmic}
\usepackage{graphicx}
\usepackage{textcomp}
\usepackage{xcolor}
\usepackage{multirow}
\usepackage{bm}
\usepackage{mathtools}
\usepackage{subcaption}
\usepackage{makecell}
\def\BibTeX{{\rm B\kern-.05em{\sc i\kern-.025em b}\kern-.08em
    T\kern-.1667em\lower.7ex\hbox{E}\kern-.125emX}}
\begin{document}

\title{Detecting deletion, insertion, and substitution errors with lattice-based multiple tokenisation confidence estimation}

\author{\IEEEauthorblockN{Jeremy H. M. Wong and Muhammad Huzaifah}
\IEEEauthorblockA{\textit{Institute for Infocomm Research (I\textsuperscript{2}R), A\textsuperscript{$\star$}STAR, Singapore}\\}
}

\maketitle

\begin{abstract}
In speech recognition, a recent framework for confidence estimation computes the probability of each word, when given the surrounding words. Unlike prior frameworks, this expresses a diversity of time alignments and implicit competing hypotheses, and is computationally stable. This paper proposes to extend this framework to predict the word error type, in addition to the confidence, thereby providing more informative feedback. The probabilities of deletion, insertion, and substitution errors can be computed efficiently from the same numerator lattice that is already used to compute the confidence. This paper also proposes to express the multiple ways that each word can be tokenised by the same tokeniser, which can accommodate for formatting variations in the text hypothesis. The multiple tokenisations are expressed as a compact lexicon graph. Experiments using a multilingual connectionist temporal classification model for confidence estimation show that the proposed extensions perform comparably against existing confusion network approaches, while improving computational stability.
\end{abstract}


\section{Introduction}

Confidence estimation in Automatic Speech Recognition (ASR) is the task of computing the probability that each hypothesised word is correct. It is similar to the task of error detection. The estimated confidence scores inform the system or user about the reliability of each hypothesised word. This can then be used to decide whether each hypothesised word should be shown to the user, or perhaps to decide whether to seek user clarification and human intervention. Confidence scores are also useful for out-of-vocabulary detection \cite{burget2008,motlicek2009} and spoken language assessment \cite{hu2015}. In addition to the confidence, it can be informative to also estimate more detailed information of the probability of whether the hypothesised word is likely to be an insertion or substitution error, or whether deletions may have occurred between hypothesised words. This is useful when ranking spoken recordings in an information retrieval system \cite{mamou2006}. It can also be used to flag out the types of errors that human transcribers make, by treating the human transcription as the hypothesis.

There are two classes of approaches to estimate confidence scores. The first is to extract the confidence directly from the decoded lattice, N-best list, or ASR model softmax output \cite{chase1997,bernardis1998,wessel1998,evermann2000a,wessel2001,ketabdar2010,evermann2000,ogawa2012,rumberg2025}. This represents the ASR model's own belief that the hypothesis is correct. However, ASR models are often not explicitly trained to express well-calibrated confidence scores. The second class is to explicitly train a separate model, referred to as a Confidence Estimation Module (CEM), to compute the confidence scores \cite{weintraub1997,huang2013,ogawa2015,ragni2018,qiu2021b,qiu2021}. The CEM may use the hypothesised words as inputs, along with features extracted from the ASR outputs, which can include initial confidence estimates from the first class of approaches. It can also predict error types \cite{qiu2021b}. However, it may be expensive to source diverse data to train the CEM. The CEM may then not generalise well to out-of-domain data, which is often the scenario where confidence estimation is especially useful. This paper focuses on the first class of approaches, which do not require additional training for confidence estimation, thus reducing susceptibility to poor generalisation.

Many heuristic approaches have been proposed to compute confidence scores from a decoded lattice \cite{chase1997,bernardis1998}. These typically first find the most probable time alignment path of the states that comprise the hypothesised word sequence. The term state is used to refer to either a token or blank. Then, the per-frame token probabilities are aggregated into a confidence score for each word. These are referred to as aggregate approaches. However, this only considers one possible time alignment and may not express the anfractuous competing hypotheses. It is possible to aggregate these probabilities over the range of start and end times of each word \cite{wessel1998,evermann2000a,wessel2001} and to consider all paths through each state \cite{ketabdar2010}. Work in \cite{evermann2000} extends upon this by converting a lattice or N-best list into a Confusion Network (CN), expressing competing hypotheses. A CN is a series of confusion sets that each represent competing words at its word position, along with their probabilities. The confidence for the hypothesised word can then be read off from each confusion set. It is also easy to read off the insertion, deletion, and substitution probabilities from the CN \cite{ogawa2012}.

The confidence score quality may be influenced by the diversity of the competing hypotheses that are expressed, but this is limited by the computational time and memory of the lattice generation beam search. This becomes especially problematic in current Connectionist Temporal Classification (CTC) \cite{graves2006} models that often have an output vocabulary that spans up to tens of thousands of tokens. Extensive pruning may be needed, which may then yield a sparsity that adversely impacts the confidence quality. A recent alternative approach in \cite{rumberg2025} proposed to re-interpret the confidence as the probability of a word, when given the surrounding context of past and future hypothesised words, referred to in this paper as the contextual approach. This is more computationally manageable, as the confidence can be computed by considering only the hypothesised word sequence and its various time alignments, referred to as a numerator lattice \cite{valtchev1997}, instead of the plethora of competing hypotheses. This can be applied to ASR models that are Markovian, such as CTC.

This paper proposes to extend the contextual approach to compute not only confidence scores, but also probabilities of insertion, deletion, and substitution errors. These can be expressed from the framework of the re-interpreted confidence and computed efficiently from the same numerator lattice. This paper also builds upon prior work by presenting a comprehensive empirical comparison of the quality of the estimated confidence scores and error type prediction, between the CN and contextual approaches.

Estimating confidence using the aggregate and contextual approaches often involves computing a numerator lattice that represents multiple possible time alignments of the state sequences that express the hypothesised word sequence. Besides the time alignments, another potential source of variability is that, within a single tokeniser, there are multiple possible ways to decompose the hypothesised words into tokens. This paper investigates expressing these multiple tokenisations within the numerator lattice. This more comprehensively expresses uncertainty in the multiple ways that each word can be tokenised. More importantly, it provides a mechanism to accommodate for variations in text formatting, which may be practically useful when the hypothesised word sequence is supplied by a system or humans that may not follow the specific format conventions favoured by the confidence estimating model.

\section{Lattice confidence}

\begin{table}[!t]
\centering
\caption{Lattice-based confidence estimation capabilities}
\label{tab:confidence_capabilities}
\tabcolsep=4pt
\begin{tabular}{l|ccc}
\hline
&\multicolumn{3}{c}{Has capability to compute}\\
Approach&confidence&deletion, insertion, substitution&error correction\\
\Xhline{1.2pt}
aggregate&yes&no&no\\
contextual&yes&\textbf{new}&no\\
CN&yes&yes&yes\\
\hline
\end{tabular}
\end{table}

ASR models can often hypothesise multiple competing word sequences, expressed as an N-best list or lattice. It is possible to estimate the model's confidence of a word sequence directly from this lattice. Unlike using a CEM, this approach does not require additional data and computational resources to train a separate CEM, which reduces the risk of poor generalisation beyond the CEM's training data. Three lattice-based confidence estimation approaches are considered in this paper. Although this paper uses CTC, some of these approaches may be extensible to hybrid \cite{bourlard1994} and transducer \cite{graves2012} models. These approaches allow the word sequence to be from either the same confidence-estimating ASR model or from any other source, such as when validating the quality of human transcribers.

Table \ref{tab:confidence_capabilities} compares the capabilities of the three confidence estimation approaches. The aggregate approach is able to compute confidence scores, representing the probability that each hypothesised word is correct. After the proposals in this paper, both the contextual and CN approaches are able to additionally compute probabilities of deletion, insertion, and substitution errors. The CN approach is also capable of hypothesising alternative words, empowering error correction.

\subsection{Aggregate forced-alignment}

One heuristic confidence approach is as follows. First, find the 1-best sequence of states per frame, including blanks, which can represent the hypothesised word sequence, from either the decoding lattice or forced alignment. If this comes from a forced alignment, then it can be computed as the most probable path. Then, aggregate the non-blank token probabilities for each word into confidence scores. This paper considers aggregating as either a mean or maximum,
\begin{equation}
c_k\!=\!\frac{\sum_{t:\tau_t\in w_k,\tau_t\ne\epsilon}\!P_\text{CTC}\!\left(\tau_t\middle|\mathbf{O}\right)}{\sum_{t:\tau_t\in w_k,\tau_t\ne\epsilon}\!1}\quad\text{or}\quad c_k\!=\!\!\!\!\!\!\!\max_{t:\tau_t\in w_k,\tau_t\ne\epsilon}\!\!\!\!\!\!\!P_\text{CTC}\!\left(\tau_t\middle|\mathbf{O}\right)\!\!,
\end{equation}
where $c_k$ is the confidence of the word at position $k$, $t$ is the frame index, $\tau_t$ is the state at frame $t$ according to the forced alignment, $w_k$ is the $k$th hypothesised word, $\epsilon$ is the blank symbol, $\mathbf{O}$ are the input features, and $P_\text{CTC}(\tau_t|\mathbf{O})$ is computed at the output softmax. An alternative may be to instead compute the aggregate as a product. This is more mathematically grounded, as the total probability of a word can be computed as the joint probability of the tokens that form the word. However, this has the potential to bias the confidence in favour of words comprising shorter token sequences. Blank probabilities are avoided, as they may be less informative about the discrimination between words, than non-blank probabilities.

\subsection{Confusion network}

The aggregate approach only uses the 1-best state sequence, so it is only weakly influenced by competing word sequences and time alignments, through the CTC softmax sum-to-one constraint. It also does not facilitate error type prediction. The CN approach overcomes some of these limitations. This computes confidence scores as follows. First, beam search computes a lattice of competing word sequences, thereby explicitly considering the influence of competing hypotheses and potentially the diversity of time alignments. Then, the lattice is converted into a CN, using algorithms such as \cite{evermann2000,mangu2000,xu2011}. A CN is a series of confusion sets that each contain the possible words or null transition at each word position, along with their probabilities. A minimum edit distance alignment between the CN and the hypothesis is computed. Each confusion set is either aligned with a hypothesised word or resides between consecutive hypothesised words. The confidence score of each hypothesised word is then read off its aligned confusion set as the confusion set's probability of that word if it exists within the set, and zero otherwise,
\begin{equation}
c_k=P\left(\widetilde{w}_k=w_k\middle|\mathbf{O}\right),
\label{eq:confidence_cn}
\end{equation}
where $\widetilde{w}_k$ is a random variable representing a possible word within the confusion set that is aligned with the $k$th hypothesised word, $w_k$. In \eqref{eq:confidence_cn}, the confidence is interpreted as the model's probability of word $w_k$. The probability of an insertion error at that word position is the probability of a null transition, $\emptyset$, within that aligned confusion set, and zero if a null transition does not exist,
\begin{equation}
i_k=P\left(\widetilde{w}_k=\emptyset\middle|\mathbf{O}\right).
\end{equation}
The probability of a substitution error is the sum of the probabilities of all other words within that confusion set,
\begin{equation}
s_k=\sum_{w\not\in\left\{w_k,\emptyset\right\}}P\left(\widetilde{w}_k=w\middle|\mathbf{O}\right).
\end{equation}
The confidence, insertion, and substitution probabilities sum to one, $c_k+i_k+s_k=1$. There may be one or more confusion sets aligned to reside between consecutive hypothesised words. The probability that no deletion errors have occurred between two hypothesised words is the product of the probabilities of null transitions of the confusion sets between these words. The probability of one or more deletion errors after the $k$th hypothesised word is then one minus this,
\begin{equation}
d_k=1-\prod_{k^\prime\in\mathcal{K}_k} P\left(\widetilde{w}_{k^\prime}=\emptyset\middle|\mathbf{O}\right),
\end{equation}
where $\mathcal{K}_k$ is the set of confusion sets that are aligned between the hypothesised words at positions $k$ and $k+1$.

Often, extensive pruning needs to be applied to the beam search, to remain within the available computational memory budget. This yields sparsity, which may omit many of the competing words and state time alignments. Such sparsity may adversely impact the quality of the estimated confidence scores. In practice, it can also be difficult to tune the pruning hyper-parameters to achieve computational stability over a wide variety of application scenarios.

Although not investigated in this paper, the CN approach not only empowers error detection through confidence estimation, but can also be used for error correction. Within each confusion set, if the most probable word or null is not the same as the hypothesised word or null, then this alternative can be proposed as the correction.

\subsection{Contextualise on surrounding words}

A key advantage of the contextual approach is that it avoids the need for careful tuning of pruning and sparsity of the CN approach, while still expressing competing word sequences unlike the aggregate approach. The contextual approach uses only the numerator lattice, without explicitly expressing competing word sequences, while still implicitly considering the probabilities of these unexpressed competing word sequences. The contextual approach also computes the confidence over the diversity of state time alignments.

A user may expect a confidence score to be interpreted as the probability that the hypothesised word is correct. However, computing a confidence that exactly matches with such an interpretation is not trivial. In the CN approach, the confidence in \eqref{eq:confidence_cn} is interpreted as the probability that the model believes that the word at position $k$ should be the hypothesised word, $w_k$, independently of other hypothesised words along the sequence. The contextual approach, following the formulation in \cite{rumberg2025}, changes the interpretation of the confidence score to the probability that the word at position $k$ should be $w_k$, when now given the surrounding hypothesised words,
\begin{align}
c_k&=P\left(\widetilde{w}_k=w_k\middle|\bm{w}_{1:k-1}\cdots\bm{w}_{k+1:K},\mathbf{O}\right)\label{eq:contextual_confidence}\\
&=\frac{P\left(\bm{w}_{1:K}\middle|\mathbf{O}\right)}{P\left(\bm{w}_{1:k-1}\cdots\bm{w}_{k+1:K}\middle|\mathbf{O}\right)},\label{eq:contextual_fraction}
\end{align}
where $K$ is the length of the hypothesised word sequence. Here, $\bm{w}_{1:k-1}\cdots\bm{w}_{k+1:K}$ is used to represent all possible word sequences that begin with $\bm{w}_{1:k-1}$ and end with $\bm{w}_{k+1:K}$, including sequences with nothing in between, $w_k$ in between, and any other sequence of one or more words in between.

From the numerator lattice, forward and backward probabilities can be computed under a log semiring. The forward probability, $\alpha_t(\tau)$, is the probability of traversing through all possible prefix state sequences that can represent the initial portion of the hypothesised words and then being at state $\tau$ at frame $t$. The backward probability, $\beta_t(\tau)$, is the probability of traversing in reverse through all possible suffix state sequences that can represent the final portion of the hypothesised words and then being at state $\tau$ at frame $t$.

The numerator in \eqref{eq:contextual_fraction} is the probability of the hypothesised word sequence, which can be computed as the total probability of the numerator lattice. This can be computed as $P(\bm{w}_{1:K}|\mathbf{O})=\sum_{\tau\in{\widehat{\mathcal{E}}(w_K,K)}}\alpha_T(\tau)$, which is the sum over the final frame, $T$, forward probabilities, over the set of possible last states in the final word. Here, $\widehat{\mathcal{E}}(w,k)$ is the set of the possible last states of word $w$ at position $k$, including trailing blanks. The word position is explicitly expressed in this set to accommodate for the possibility of repeated identical words in the hypothesised word sequence. The set notation in this section is chosen to already express the possibility of multiple ways to tokenise each word, which is the proposal that is described in section \ref{sec:multiple_tokenisation}. If only a single tokenisation is considered, as in prior work \cite{rumberg2025}, then $\widehat{\mathcal{E}}(w_K,K)$ only contains a single token and blank.

From \cite{rumberg2025}, the denominator in \eqref{eq:contextual_fraction} is computed as follows. First, correct the forward probability to compute the probability of arriving at each state, only from previous states that represent different tokens,
\begin{equation}
\alpha^\star_t\left(\tau\right)=\left\{\begin{matrix*}[l]\alpha_t\left(\tau\right)-\alpha_{t-1}\left(\tau\right)P_\text{CTC}\left(\widetilde{\tau}_t=\tau\middle|\mathbf{O}\right)&\text{, if }t>1\\\alpha_t\left(\tau\right)&\text{, if }t=1\end{matrix*}\right..
\end{equation}
This correction means that frame $t$ must be the first frame along the state sequence that arrives at state $\tau$. Analogously, compute the probability of arriving in reverse at each state, only from next states that represent different tokens,
\begin{equation}
\beta^\star_t\left(\tau\right)=\left\{\begin{matrix*}[l]\beta_t\left(\tau\right)-\beta_{t+1}\left(\tau\right)P_\text{CTC}\left(\widetilde{\tau}_t=\tau\middle|\mathbf{O}\right)&\text{, if }t<T\\\beta_t\left(\tau\right)&\text{, if }t=T\end{matrix*}\right..
\end{equation}
This correction aims toward \eqref{eq:word_alpha_beta}, with $\alpha^\star_t(w)$ and $\beta^\star_t(w)$ representing the probabilities of entering the last and first tokens of each word exactly at frame $t$ in the forward and backward directions respectively. The corrected forward and backward probabilities are accumulated over the last tokens of each word for forward and first tokens of each word for backward,
\begin{equation}
\alpha^\star_t\left(w_k\right)=\!\!\!\sum_{\tau\in\mathcal{E}\left(w_k,k\right)}\!\!\!\alpha^\star_t\left(\tau\right)\quad\text{and}\quad\beta^\star_t\left(w_k\right)=\!\!\!\sum_{\tau\in\mathcal{S}\left(w_k,k\right)}\!\!\!\beta^\star_t\left(\tau\right),
\label{eq:word_alpha_beta}
\end{equation}
where $\mathcal{E}(w,k)$ and $\mathcal{S}(w,k)$ are the sets of all possible last and first tokens of word $w$ respectively, not including blank. The denominator in \eqref{eq:contextual_fraction} is then computed as
\begin{align}
&P\left(\bm{w}_{1:k-1}\cdots\bm{w}_{k+1:K}\middle|\mathbf{O}\right)\label{eq:contextual_denominator}\\
&=\left\{\begin{matrix*}[l]\sum_{t=1}^T\beta^\star_t\left(w_{k+1}\right)&\text{, if }k=1\\\sum_{t=1}^{T-1}\beta^\star_{t+1}\left(w_{k+1}\right)\sum_{t^\prime=1}^t\alpha^\star_{t^\prime}\left(w_{k-1}\right)&\text{, if }1<k<K\\\sum_{t=1}^T\alpha^\star_t\left(w_{k-1}\right)&\text{, if }k=K\end{matrix*}\right..\notag
\end{align}
The term $\sum_{t^\prime=1}^t\alpha^\star_{t^\prime}(w_{k})$ is interpreted as the probability of observing words $\bm{w}_{1:k}$, followed by any other words or null, within frames 1 to $t$. For any $t^\prime<t$, $\alpha^\star_{t^\prime}(w_{k})$ is implicitly multiplied by 1 for each frame between $t^\prime$ and $t$, before being multiplied with $\beta^\star_{t+1}(w_{k+1})$, which expresses all possible in-between paths. This is one way that the contextual approach implicitly expresses competing hypotheses while computing the confidence. Note that an accurate implementation for standard CTC requires omission of paths that do not have a blank state that separates consecutive identical words between $w_{k-1}$ and $w_{k+1}$ in the denominator of \eqref{eq:contextual_fraction}.

Future work may consider addressing the following issues. First, using the numerator lattice of only the hypothesised word sequence omits paths where the second word starts from the first frame and the second-last word ends at the last frame, from the denominator in \eqref{eq:contextual_fraction}, thus overestimating the confidences for these two word positions. Second, if the hypothesis has a deleted word, then the surrounding two words will often have low confidences, because the denominator in \eqref{eq:contextual_fraction} becomes large around the deleted word position.

\section{Predict deletion, insertion, and substitution error}

Prior work introducing the contextual approach \cite{rumberg2025} only considers estimating confidence scores. This paper proposes to extend the contextual approach to also predict the probabilities of deletion, insertion, and substitution errors. The probability of one or more deletion errors after word position $k$ is proposed to be interpreted as
\begin{align}
d_k&=1-P\left(\widetilde{w}_{k^\prime}=\emptyset\middle|\bm{w}_{1:k}\cdots\bm{w}_{k+1:K},\mathbf{O}\right)\\
&=1-\frac{P\left(\bm{w}_{1:K}\middle|\mathbf{O}\right)}{P\left(\bm{w}_{1:k}\cdots\bm{w}_{k+1:K}\middle|\mathbf{O}\right)},\label{eq:contextual_deletion_fraction}
\end{align}
where $\widetilde{w}_{k^\prime}$ is a random variable representing possible words that can exist between word positions $k$ and $k+1$. The numerator in \eqref{eq:contextual_deletion_fraction} is the same as that in \eqref{eq:contextual_fraction}. The denominator is the probability of all word sequences that begin with $\bm{w}_{1:k}$ and end with $\bm{w}_{k+1:K}$, including the hypothesised word sequence that has a null transition between $\bm{w}_{1:k}$ and $\bm{w}_{k+1:K}$. This can be computed similarly to \eqref{eq:contextual_denominator}, with $k-1$ replaced with $k$. A limitation with this is the inability to predict the number of deletion errors between two consecutive hypothesised words. Only the probability of at least one or more deletions between words can be computed. As opposed to this, it is possible to predict the number of deletion errors with the CN approach.

Extrapolating from \eqref{eq:contextual_confidence}, the probability of an insertion error is proposed to be interpreted as
\begin{align}
i_k&=P\left(\widetilde{w}_k=\emptyset\middle|\bm{w}_{1:k-1}\cdots\bm{w}_{k+1:K},\mathbf{O}\right)\\
&=\frac{P\left(\bm{w}_{1:k-1}\bm{w}_{k+1:K}\middle|\mathbf{O}\right)}{P\left(\bm{w}_{1:k-1}\cdots\bm{w}_{k+1:K}\middle|\mathbf{O}\right)}.
\label{eq:contextual_insertion}
\end{align}
This expresses the probability that a null transition occurs between words $w_{k-1}$ and $w_{k+1}$, given the surrounding words, meaning that $w_k$ should instead be null. The denominator of \eqref{eq:contextual_insertion} is the same as that of \eqref{eq:contextual_fraction}. A naive and inefficient computation of the numerator is to re-generate the numerator lattice with each word position omitted in its turn, and then compute the total probability of each re-generated numerator lattice. It is possible to compute the numerator for all values of $k$ from the single numerator lattice of the original hypothesised word sequence, analogously to \eqref{eq:contextual_denominator}. The difference is that $P(\bm{w}_{1:k-1}\cdots\bm{w}_{k+1:K}|\mathbf{O})$ includes paths that traverse all possible words and null in between $w_{k-1}$ and $w_{k+1}$, while $P(\bm{w}_{1:k-1}\bm{w}_{k+1:K}|\mathbf{O})$ only includes paths that proceed directly from $w_{k-1}$ to $w_{k+1}$  without any non-null words in between. The forward and backward probabilities can be accumulated over the last states of each word, now with trailing blanks for forward, and similarly over first tokens of each word for backward. This yields a forward probability of traversing through all possible prefix state sequences that can represent the initial portion of the hypothesised word sequence and then residing within the last states of word $w_k$ at frame $t$, $\widehat{\alpha}_t(w_k)=\sum_{\tau\in\widehat{\mathcal{E}}(w_k,k)}\alpha_t(\tau)$. The accumulated backward probability traverses through all possible suffix state sequences that can represent the latter portion of the hypothesised word sequence and then resides within the first tokens of word $w_k$ at frame $t$, $\widehat{\beta}_t(w_k)=\sum_{\tau\in\mathcal{S}(w_k,k)}\beta_t(\tau)$. Note that unlike \eqref{eq:word_alpha_beta}, the uncorrected $\alpha$ and $\beta$ are used here. The numerator in \eqref{eq:contextual_insertion} is then computed as
\begin{align}
&P\left(\bm{w}_{1:k-1}\bm{w}_{k+1:K}\middle|\mathbf{O}\right)\label{eq:insertion_numerator}\\
&=\left\{\begin{matrix*}[l]\sum_{t=1}^T\widehat{\beta}_t\left(w_{k+1}\right)\prod_{t^\prime=1}^{t-1}P_\text{CTC}\left(\widetilde{\tau}_{t^\prime}=\epsilon\middle|\mathbf{O}\right)&\text{, if }k=1\\\sum_{t=1}^{T-1}\widehat{\beta}_{t+1}\left(w_{k+1}\right)\widehat{\alpha}_t\left(w_{k-1}\right)&\text{, if }1<k<K\\\widehat{\alpha}_T\left(w_{k-1}\right)&\text{, if }k=K\end{matrix*}\right..\notag
\end{align}
The product $\widehat{\beta}_{t+1}\left(w_{k+1}\right)\widehat{\alpha}_t\left(w_{k-1}\right)$ only permits paths without any words between $w_{k-1}$ and $w_{k+1}$, $\widehat{\beta}_t(w_{k+1})\prod_{t^\prime=1}^{t-1}P_\text{CTC}(\widetilde{\tau}_{t^\prime}=\epsilon|\mathbf{O})$ only allows blanks before $w_{k+1}$, and $\widehat{\alpha}_T$ already includes trailing blanks. The confidence, insertion, and substitution probabilities sum to one. Thus, the substitution probability is proposed to be
\begin{align}
s_k&=P\left(\widetilde{w}_k\not\in\left\{w_k,\emptyset\right\}\middle|\bm{w}_{1:k-1}\cdots\bm{w}_{k+1:K},\mathbf{O}\right)\label{eq:contextual_substitution}\\
&=1-c_k-i_k.
\end{align}

\section{Multiple tokenisations from one tokeniser}
\label{sec:multiple_tokenisation}

Both the aggregate and contextual approaches often use a numerator lattice that expresses only a single tokenisation of the hypothesised word sequence. Such a numerator lattice expresses a diversity of time alignments, but does not express a diversity of tokenisations. From a single tokeniser, multiple different tokenisations of the same word are possible. For example, a SentencePiece \cite{kudo2018} tokeniser usually includes graphemes within its set of tokens. Therefore, the word \emph{hello} can be validly tokenised as at least [\emph{\textunderscore hello}], [\emph{\textunderscore h}, \emph{e}, \emph{l}, \emph{l}, \emph{o}], and [\textunderscore, \emph{h}, \emph{e}, \emph{l}, \emph{l}, \emph{o}]. This diversity of tokenisations is even more useful when considering how text may be formatted for display. For example, the word expressed in display format as \emph{50}, when considering both display and spoken form, may be expressed as the token sequences of [\emph{\textunderscore 5}, \emph{0}], [\textunderscore, \emph{5}, \emph{0}], [\emph{\textunderscore fifty}], [\emph{\textunderscore five}, \emph{\textunderscore zero}], [\emph{\textunderscore five}, \emph{\textunderscore oh}], [\emph{\textunderscore f}, \emph{i}, \emph{f}, \emph{t}, \emph{y}], and so on, all from the same tokeniser. Also, hyphenated words such as \emph{out-perform} can be expressed as \emph{out perform} or \emph{outperform}. In certain applications, the hypothesised word sequence may not have been generated by the same CTC model that is used for confidence estimation. These may even come from human annotators. If only a single tokenisation is considered, then mismatches between the formatting conventions in the hypothesised word sequence and those that the CTC model expects may penalise the confidence scores. It may thus be useful to accommodate different text formatting conventions, by considering multiple tokenisations.

\begin{figure}[!t]
\centering
\begin{subfigure}[b]{0.15\textwidth}
\includegraphics[width=\textwidth]{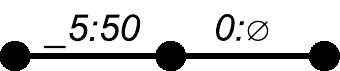}
\caption{Single tokenisation}
\label{fig:single_tokenisation}
\end{subfigure}
\begin{subfigure}[b]{0.333\textwidth}
\includegraphics[width=\textwidth]{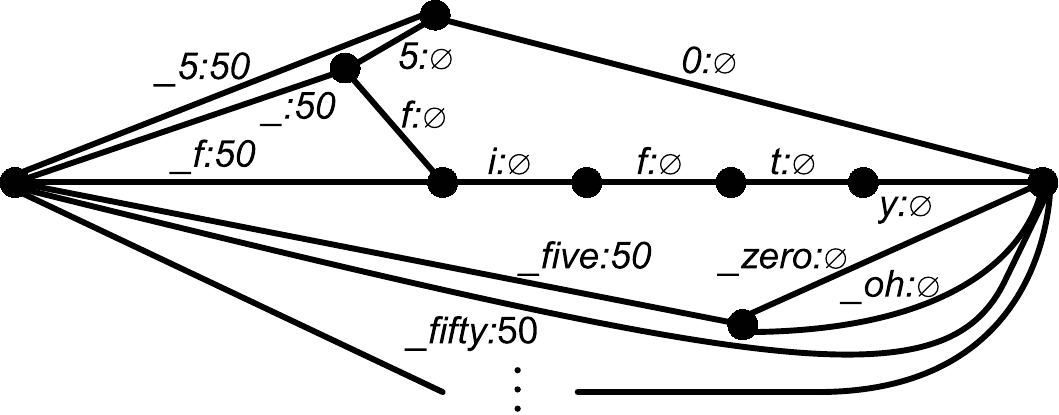}
\caption{Multiple tokenisations}
\label{fig:all_tokenisations}
\end{subfigure}
\caption{L FST maps between token sequences and words}
\end{figure}

The numerator lattice for CTC can be generated through beam search along a HLG graph. G is a finite state acceptor that represents the hypothesised word sequence. L is a Finite State Transducer (FST) expressing a mapping between words and token sequences, analogous to the role of the tokeniser. H is an FST representing a mapping between tokens and CTC states, which is the set of tokens and blank. These three are composed together to form HLG. An example of an L FST that uses only a single tokenisation is shown in Fig. \ref{fig:single_tokenisation}. Fig. \ref{fig:all_tokenisations} shows an example of the same word with multiple tokenisations. This paper proposes that such an extended L FST, which expresses multiple tokenisations from the same tokeniser, can be composed within the HLG, and then used to compute the numerator lattice. This numerator lattice now expresses a diversity of tokenisations and text formattings, in addition to the previous diversity of time alignments. This can be applied to both the aggregate and contextual approaches. In the contextual approach, the sets $\widehat{\mathcal{E}}$, $\mathcal{E}$, and $\mathcal{S}$ can be modified to include multiple first and last tokens for each word. In the aggregate approach, the 1-best path from this lattice expresses not only the most probable time alignment, but also the most probable tokenisation.

The extended L FST can be created as follows. A large N-best list of tokenisations of all forms of a word is computed from a single SentencePiece tokeniser, and deduplicated, representing a lexicon to map a word to possible token sequences. The N-best list is expressed as an FST, by joining the starts and ends of linear chains that each represent a tokenisation. Finally, the FST can be expressed compactly, by using determinisation to merge prefix paths and minimisation to merge suffix paths. This paper equally weighs all tokenisations.

This multiple tokenisation extension is applicable to languages for which a SentencePiece tokeniser only expresses tokens as word or sub-word units, without tokens that cross word boundaries. This is often the case when the language uses a space as a word separator and has relatively consistent word separation rules, such as English and Indonesian. This is so that there can be a separate L FST for each word. Future work may consider extending this to a wider variety of languages that have more diverse mechanisms for tokenisation and word separation, such as Mandarin and Thai.


\section{Experiments}

\begin{table*}[!t]
\centering
\caption{Compare confidence estimation when using either single tokenisation or all tokenisations}
\label{tab:multiple_tokenisation}
\tabcolsep=4.8pt
\begin{tabular}{l|lc|ccc|ccc|ccc}
\hline
&Confidence&&\multicolumn{3}{c|}{LS test-other}&\multicolumn{3}{c|}{GS2 Indonesian}&\multicolumn{3}{c}{AMI SDM}\\
Hypothesis from&approach&Tokenisations&NCE&AUC-ROC&AUC-PR&NCE&AUC-ROC&AUC-PR&NCE&AUC-ROC&AUC-PR\\
\Xhline{1.2pt}
\multirow{4}{*}{CTC-conformer}&\multirow{2}{*}{aggregate}&1-best&0.131&0.921&0.640&0.211&0.876&0.534&0.192&0.879&0.511\\
&&all&0.127&0.921&0.644&0.208&0.876&0.540&0.191&0.879&0.513\\
\cline{2-12}
&\multirow{2}{*}{contextual}&1-best&0.092&0.924&0.633&0.167&0.863&0.600&-0.536&0.811&0.726\\
&&all&0.146&0.924&0.630&0.175&0.863&0.610&-0.535&0.811&0.728\\
\hline
\multirow{4}{*}{omniASR-LLM-7B}&\multirow{2}{*}{aggregate}&1-best&-0.538&0.925&0.721&0.503&0.944&0.227&0.511&0.970&0.296\\
&&all&-0.531&0.924&0.731&0.504&0.944&0.228&0.510&0.970&0.296\\
\cline{2-12}
&\multirow{2}{*}{contextual}&1-best&-1.155&0.928&0.689&0.223&0.938&0.252&-0.771&0.902&0.373\\
&&all&-1.028&0.928&0.686&0.246&0.938&0.250&-0.759&0.902&0.373\\
\hline
\end{tabular}
\end{table*}

The experiments estimated confidence using a CTC model, referred to as CTC-conformer. This comprised a speech encoder initialised as MERaLiON-SpeechEncoder-2 \cite{meralion_speechencoder2}, with 2 convolutional neural network layers, followed by 24 conformer layers. The embeddings from the conformer layers were combined through a weighted sum, and used as input into two bidirectional long short-term memory layers with 768 nodes per direction per layer, followed by a 32K-dimensional softmax output. Self-conditioning \cite{nozaki2021} was used on conformer layers 5, 11, and 17. The model was fine-tuned for CTC on 140K hours of data, covering the languages of English, Indonesian, Malay, Mandarin, Tamil, Thai, and Vietnamese. This comprised many open-source datasets, such as LibriSpeech (LS) \cite{panayotov2015}, GigaSpeech (GS) \cite{chen2021,yang2025}, AIShell \cite{bu2017}, and Common Voice \cite{ardila2020}, as well as many internal datasets. The model was fine-tuned for 7 epochs, and a final model was obtained as an equally-weighted average of the parameters of the best 10 checkpoints, as measured on the cross-validation set \cite{chen2017,utans1996}. A SentencePiece tokeniser with 32K tokens was also trained on the reference transcriptions of these data.

Three test sets assess the confidence quality across languages and ASR performance ranges. LS test-other comprises 5.1 hours of read English from audiobooks. AMI Single Distant Microphone (SDM) \cite{carletta2005} comprises 9 hours of spontaneous English in a multi-party meeting. The audio is recorded from a single far-field microphone, with noticeable reverberation. The utterances were already pre-segmented into single-speaker segments. The Indonesian test set from GS2 \cite{yang2025} comprises 10 hours of spontaneous speech from YouTube.

Confidence quality was measured using Normalised Cross-Entropy (NCE) \cite{siu1997}, and Area Under the Curve (AUC) of the Receiver Operating Characteristic (ROC) \cite{ragni2018} and negative-class Precision-Recall (PR) \cite{davis2006,qli2019b,qiu2021}. NCE measures how well-calibrated the confidence is toward the interpretation as a probability that a word is correct. However, poor calibration can be simply fixed by rescaling with a monotonic function \cite{evermann2000a}. AUC-ROC and AUC-PR instead measure how well wrong words are ranked below correct words. Incorrect ranking cannot be fixed by monotonic rescaling. AUC-ROC considers all hypothesised words, while negative-class AUC-PR focuses on wrong words, which is often the minority class. The same three measures were computed in-between every consecutive pair of hypothesised words, to evaluate deletion error prediction. Here, multiple consecutive deletions were counted as one error, as the proposed contextual extension cannot discriminate between them. Each hypothesised word can either be Correct, a Substitution, or an Insertion (CSI). The CSI macro-F1 was used to evaluate these error type predictions. This was computed by first predicting the error type with the maximum CSI probability, and then measuring the macro-F1 score. The unweighted averaging alleviates CSI class imbalance.

\begin{table}[!t]
\centering
\caption{WER (\%)$\downarrow$ performance of speech recognition models}
\label{tab:wer}
\begin{tabular}{l|ccc}
\hline
ASR model&LS test-other&GS2 Indonesian&AMI SDM\\
\Xhline{1.2pt}
CTC-conformer&6.60&16.62&32.64\\
omniASR-LLM-7B&3.89&23.52&78.39\\
\hline
\end{tabular}
\end{table}

The hypothesised word sequences were from two ASR models. First was the same CTC-conformer that was used for confidence estimation, decoded using the TorchAudio \cite{hwang2023} GPU decoder with a beam of 4. Second was omniASR-LLM-7B \cite{omnilingual} for the situation when the ASR and confidence estimation models differ. This prompts a large language model with a concatenation of  text prompt embeddings and speech encoder embeddings from the audio. It supports multiple languages including English and Indonesian. Greedy decoding was used, and the language identity was included in the prompt. The Word Error Rates (WER) of these two ASR models are shown in Table \ref{tab:wer}, suggesting that omniASR-LLM-7B performs well in controlled conditions, like read English. CTC-conformer generalises better to data that may have been less diversely represented in the training data, such as Indonesian and far-field speech.

\begin{table}[!t]
\centering
\caption{Method of aggregating forced alignment non-blank probabilities, on LS test-other with hypotheses from CTC-conformer}
\label{tab:aggregation_method}
\begin{tabular}{c|ccc}
\hline
Aggregation&NCE$\uparrow$&AUC-ROC$\uparrow$&AUC-PR$\uparrow$\\
\Xhline{1.2pt}
mean&0.131&0.921&0.640\\
max&-0.045&0.868&0.719\\
\hline
\end{tabular}
\end{table}

The first experiment establishes the baseline of the aggregate confidence estimation approach, by comparing between mean and max aggregation of the probabilities across the non-blank states of each word. LS test-other was used, and hypothesised word sequences were obtained from CTC-conformer. Using the same CTC-conformer, numerator lattices were generated from these hypotheses, and the most likely state sequence was used as the forced alignment. The confidence was then aggregated over the probabilities of non-blank tokens for each word along the forced alignment. Table \ref{tab:aggregation_method} shows that mean aggregation yields better NCE and AUC-ROC, suggesting better calibration, and also better discriminability between correct and wrong words when considering all hypothesised words. Max aggregation yields better AUC-PR, suggesting that it is better at flagging out wrong words. Subsequent experiments use mean aggregation.

\begin{table*}[!t]
\centering
\caption{Compare confidence and error type prediction between the confidence estimation approaches}
\label{tab:full_comparison}
\begin{tabular}{l|l|l|ccc|ccc|c}
\hline
&&Confidence&&&&deletion&deletion&deletion&CSI\\
Test set&Hypothesis from&approach&NCE$\uparrow$&AUC-ROC$\uparrow$&AUC-PR$\uparrow$&NCE$\uparrow$&AUC-ROC$\uparrow$&AUC-PR$\uparrow$&macro-F1$\uparrow$\\
\Xhline{1.2pt}
\multirow{6}{*}{LS test-other}&\multirow{3}{*}{CTC-conformer}&aggregate&0.127&0.921&0.644&-&-&-&-\\
&&contextual&0.146&0.924&0.630&-0.279&0.654&0.974&0.480\\
&&CN&0.062&0.895&0.629&-2.448&0.619&0.720&0.548\\
\cline{2-10}
&\multirow{3}{*}{omniASR-LLM-7B}&aggregate&-0.531&0.924&0.731&-&-&-&-\\
&&contextual&-1.028&0.928&0.686&-0.992&0.862&0.863&0.506\\
&&CN&-1.035&0.898&0.678&-0.821&0.769&0.706&0.493\\
\hline
\multirow{6}{*}{GS2 Indonesian}&\multirow{3}{*}{CTC-conformer}&aggregate&0.208&0.876&0.540&-&-&-&-\\
&&contextual&0.175&0.863&0.610&-0.121&0.787&0.700&0.477\\
&&CN&-0.320&0.817&0.636&-1.227&0.684&0.737&0.493\\
\cline{2-10}
&\multirow{3}{*}{omniASR-LLM-7B}&aggregate&0.504&0.944&0.228&-&-&-&-\\
&&contextual&0.246&0.938&0.250&-0.989&0.749&0.900&0.688\\
&&CN&0.012&0.922&0.311&-1.144&0.708&0.639&0.596\\
\hline
\multirow{6}{*}{AMI SDM}&\multirow{3}{*}{CTC-conformer}&aggregate&0.191&0.879&0.513&-&-&-&-\\
&&contextual&-0.535&0.811&0.728&-0.529&0.833&0.453&0.446\\
&&CN&-0.811&0.808&0.650&-2.449&0.620&0.804&0.422\\
\cline{2-10}
&\multirow{3}{*}{omniASR-LLM-7B}&aggregate&0.510&0.970&0.296&-&-&-&-\\
&&contextual&-0.759&0.902&0.373&-10.333&0.771&0.913&0.676\\
&&CN&0.120&0.960&0.347&-1.332&0.791&0.602&0.493\\
\Xhline{1.2pt}
\multicolumn{2}{l|}{\multirow{3}{*}{average over test sets and ASR models}}&aggregate&\textbf{0.168}&\textbf{0.919}&0.492&-&-&-&-\\
\multicolumn{2}{l|}{}&contextual&-0.293&0.894&\textbf{0.546}&-2.207&\textbf{0.776}&\textbf{0.801}&\textbf{0.545}\\
\multicolumn{2}{l|}{}&CN&-0.329&0.883&0.542&\textbf{-1.570}&0.699&0.702&0.508\\
\hline
\end{tabular}
\end{table*}

One of the proposals is to express multiple tokenisations of each word within the numerator lattice used in the aggregate and contextual approaches. Table \ref{tab:multiple_tokenisation} evaluates this proposal by comparing using either only one or all tokenisations in the numerator lattice. The hypothesised word sequences were obtained from either CTC-conformer or omniASR-LLM-7B. The results show comparable performance between using one or all tokenisations. However, using all tokenisations may better accommodate a wider diversity of text formatting conventions in the hypothesised word sequence, which may yield a more pleasant user experience in practice. Subsequent experiments use all tokenisations. The CTC model was trained to maximise the conditional likelihood of only a single tokenisation of the reference words. This may bias the output probability toward that tokenisation, even though other tokenisations may also be valid. Future work may consider training CTC to instead maximise the conditional likelihood of all valid tokenisations of the reference words \cite{moritz2021,grafe2025}. Such a model may yield larger improvements when confidence estimation also uses multiple tokenisations.

\begin{table}[!t]
\centering
\caption{CN confidence estimation using different decoders and N-best sizes, on LS test-other with hypotheses from CTC-conformer}
\label{tab:cn}
\begin{tabular}{l|c|ccc}
\hline
Decoder&N-best size&NCE&AUC-ROC&AUC-PR\\
\Xhline{1.2pt}
\multirow{2}{*}{TorchAudio GPU}&4&-1.265&0.759&0.663\\
&6&-0.984&0.792&0.653\\
\hline
\multirow{4}{*}{TorchAudio CPU}&4&-1.227&0.762&0.664\\
&8&-0.798&0.811&0.646\\
&16&-0.482&0.844&0.639\\
&32&-0.287&0.863&0.627\\
\hline
\multirow{11}{*}{K2}&4&-1.095&0.789&0.698\\
&8&-0.731&0.827&0.691\\
&16&-0.443&0.855&0.679\\
&32&-0.258&0.871&0.664\\
&64&-0.129&0.880&0.654\\
&128&-0.036&0.888&0.641\\
&256&0.021&0.890&0.638\\
&512&0.059&0.894&0.632\\
&1024&0.062&0.895&0.629\\
&2048&0.049&0.894&0.628\\
&4096&0.037&0.893&0.625\\
\hline
\end{tabular}
\end{table}

Next, the CN baseline is established. Three decoder implementations, of TorchAudio GPU, TorchAudio CPU, and K2 \cite{k2}, were considered. For TorchAudio, the beam size directly controls the final N-best size. In K2, pruning parameters for lattice generation were chosen to avoid CUDA out-of-memory across all test sets. Strict pruning with \emph{search\textunderscore beam}=10, \emph{output\textunderscore beam}=8, \emph{min\textunderscore active\textunderscore states}=4, and \emph{max\textunderscore active\textunderscore states}=450 were used, although initial tests showed that such strictness degraded performance for LS test-other, whose short durations could have allowed more lenient pruning. Even with this tight beam, beam search had to occasionally fall back to even stricter pruning for several GS2 Indonesian and AMI SDM utterances to avoid out-of-memory errors. A large N-best list of paths was then sampled from the lattice. Initial tests suggested that scaling the lattice probabilities during N-best sampling did not improve the confidence quality. The sampled N-best list often contains many paths that represent the same word sequence. The N-best list was then filtered for unique word sequences up to the desired N-best size, by retaining the most probable paths. The probabilities from duplicate paths were not merged, to avoid biasing toward repeated word sequences. This excludes time alignment diversity from the confidence computation. The N-best list was then converted to a CN using the algorithm in \cite{xu2011}. In older Kaldi implementations \cite{kaldi}, it is possible to convert the lattice directly to a CN. This however requires the lattice arcs or states to be marked with the word identities, which may require a finite lexicon. A SentencePiece tokeniser may not have a finite lexicon, and the beam search lattice structures may not be conducive for word marking. Therefore, N-best lists were used as intermediaries.

Table \ref{tab:cn} compares decoders and N-best sizes, using LS test-other with hypotheses from CTC-conformer. The TorchAudio GPU decoder consistently crashed on H100 GPUs above a beam of 6. The TorchAudio CPU decoder was impractically slow for beams beyond 32. The results show that NCE improves as the N-best size is increased up to 1024, suggesting better calibration. The AUC-ROC also improves, indicating improved classification between correct and wrong words, over all hypothesised words. However, the AUC-PR degrades, suggesting poorer detection of wrong words. The remaining experiment used K2 with an N-best size of 1024.

Having established the aggregate and CN baseline setups, and experimenting with multiple tokenisations, the final experiment presents a comparison between the three confidence estimation approaches, and in particular their ability to predict deletion, insertion, and substitution errors. Hypotheses were obtained from both ASR models and all three test sets were used. The average performance across all of these was computed. Table \ref{tab:full_comparison} shows the results. For the confidence, the aggregate approach yields the best NCE and AUC-ROC on average. However, it cannot predict the error type. Contextual outperforms CN for NCE, AUC-ROC, and AUC-PR on average. For error type prediction, the contextual approach outperforms CN for all metrics except for deletion-NCE. The poorer CN confidence quality may be due to the strict pruning required for computational stability.

Overall, the results show that the contextual approach performs comparably with prior approaches, across ASR models and WER ranges. The aggregate approach cannot predict error types, while it is difficult to tune the CN beam search pruning. Therefore, after the proposed extension to the contextual approach for the ability to predict deletion, insertion, and substitution errors, the contextual approach should be favoured for its computational stability.

\section{Conclusion}

This paper has proposed to extend the contextual approach of lattice-based confidence estimation to predict deletion, insertion, and substitution errors, and express multiple tokenisations of each word. The results show that this performs comparably against other lattice-based approaches. The contextual approach may therefore be favoured for its error type prediction and computational stability.

\bibliographystyle{IEEEbib}
\bibliography{refs}

\end{document}